\documentclass[10pt,twocolumn,letterpaper]{article}
\usepackage[pagenumbers]{cvpr}
\usepackage{cuted}
\def\confName{CVPR}
\def\confYear{2027}
\usepackage{amsmath,amsfonts,bm}

\def\eqref#1{equation~\ref{#1}}
\def\1{\bm{1}}

\DeclareMathAlphabet{\mathsfit}{\encodingdefault}{\sfdefault}{m}{sl}
\SetMathAlphabet{\mathsfit}{bold}{\encodingdefault}{\sfdefault}{bx}{n}

\usepackage{adjustbox}
\newcommand{\model}{G-Inverse}

\usepackage{float}
\usepackage{placeins}
\definecolor{cvprblue}{rgb}{0.21,0.49,0.74}
\usepackage[breaklinks,colorlinks,allcolors=cvprblue]{hyperref}

\title{\model{}: Generative Neural Inverse Dynamics for Deformable Objects}
\author{Qiuyi Ding$^{1}$ \qquad Kai Qiu$^{2}$ \qquad Chen Geng$^{3}$\\[3pt]
Haonan Chen$^{4}$ \qquad Laszlo A. Jeni$^{2}$ \qquad Yizhou Zhao$^{2}$\\[5pt]
{\normalsize $^{1}$University of Michigan \quad $^{2}$Carnegie Mellon University \quad $^{3}$Stanford University \quad $^{4}$Harvard University}}
\hypersetup{pdftitle={G-Inverse: Generative Neural Inverse Dynamics for Deformable Objects},
  pdfauthor={Qiuyi Ding, Kai Qiu, Chen Geng, Haonan Chen, Laszlo A. Jeni, Yizhou Zhao}}

\begin{document}
\raggedbottom
\maketitle

\begin{strip}
\centering
\includegraphics[width=\linewidth]{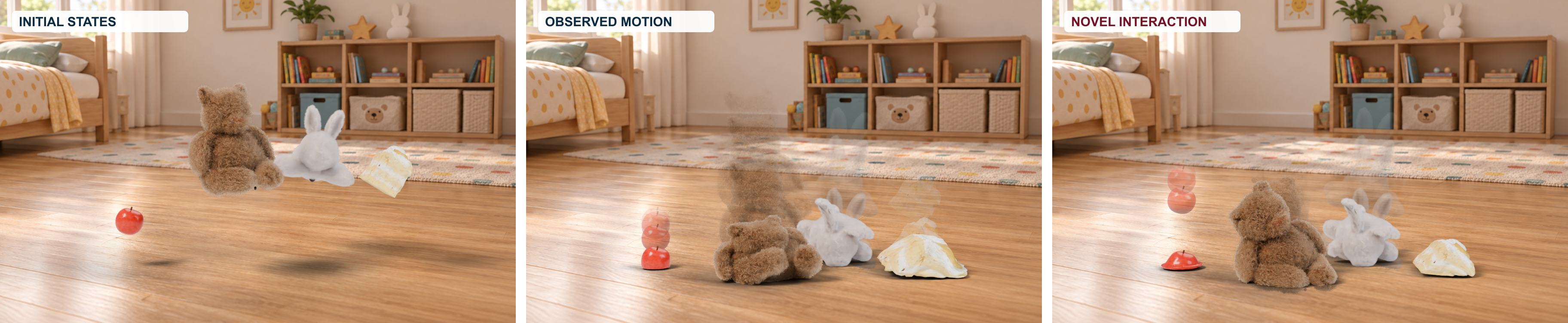}
\captionsetup{hypcap=false}
\captionof{figure}{\textbf{From observed motion to novel interactions.} \model{} predicts an object's response to a novel interaction from an observed demonstration.}
\label{fig:teaser}
\end{strip}

\begin{abstract}
Data-driven representations have enabled increasingly general models of deformable 3D objects.
However, inferring how an object will respond to new physical interactions from an observed motion sequence remains challenging: the observed trajectory entangles the object's intrinsic material behavior with its initial state and external conditions.
Existing inverse-physics approaches commonly recover parameters of a predefined material model by reproducing the observation, which does not necessarily yield a response model that remains valid beyond the demonstrated interaction.
We introduce G-Inverse, a generative neural inverse-physics framework that infers a reusable representation of an object's physical behavior from an observed 4D sequence in a single forward pass, without test-time optimization.
Our method combines a pretrained neural deformation representation with a physical simulator operating in compact deformation coordinates.
Once inferred, the object's dynamics context can be reused to generate 3D motion under new physical conditions without fitting to the target trajectories.
We demonstrate the effectiveness of our framework across diverse deformable objects in simulated and real-world interactions.
\end{abstract}

\section{Introduction}
Humans can often infer how an object will respond to new physical interactions simply by observing it in motion.
By watching a piece of fabric drape over a chair, we can intuitively imagine how it might flutter in the wind.
Similarly, watching a piece of jelly wobble on a plate gives us a sense of how it might deform when pressed.
We make these predictions without knowing the object's precise material properties or the equations governing its motion.
Endowing machines with this ability is an important step toward building predictive world models for embodied intelligence and robotics.

A common approach to inverse physics is to choose a material model and optimize its parameters until the simulated motion matches the observation~\citep{qiao2022neuphysics,li2023pac,cai2024gic}.
This approach can be effective when the chosen model captures the object's behavior, but it often requires a separate optimization for each object.
Moreover, different material parameters can explain the same observed motion yet yield different predictions under a new interaction.

What can we infer from a single interaction when the material parameters are not uniquely determined? For example, consider two objects of the same shape compressed by the same amount under otherwise identical quasi-static conditions. The object that requires a larger force offers greater resistance to compression. We use this information to predict the response to a new interaction without explicitly estimating material parameters.

To transfer this information from one interaction to another, we distinguish the shapes an object can take from how it moves between them.
Neural Object Kinematics (NeuROK)~\citep{geng2026neurok} provides compact coordinates for representing deformations across diverse objects.
While a learned kinematic space captures the range of plausible deformations, geometry alone cannot determine which deformation will occur under a given force.
Two objects with identical geometry but different materials can share the same deformation coordinates yet follow different trajectories under the same force.
We address this ambiguity by conditioning the evolution of deformation coordinates on the object's observed physical response.

\begin{itemize}
\setlength{\itemsep}{1pt}
\setlength{\parskip}{0pt}
\item We introduce \model{}, a framework that infers a dynamics context from a single demonstration.
\item We train the model on pairs of interactions with the same object and material. For example, given the deformation of an object under compression, we predict how it deforms on impact when dropped. The simulated impact provides supervision for the prediction without requiring labels for the dynamics context.
\item We evaluate \model{} on simulated and real-world interactions. In simulation, we study the prediction of deformation given the rigid motion of the object. On real-world data, we evaluate the motion of surface points under recorded controls.
\end{itemize}

\section{Related Work}

\paragraph{Inverse physics and material identification.}
A common approach to inverse physics is to recover material parameters or constitutive laws by reproducing observed motion through differentiable simulation~\citep{qiao2022neuphysics,
li2023pac,cai2024gic,ma2023learning,mittal2025uniphy}.
Recent advances in video-based system identification have extended this approach to a broader range of materials~\citep{wang2015deformation,takahashi2019video,
zhao2025toward,liu2026multi,rho2025projo4d}.
By combining neural rendering with physical simulation, existing methods can further infer physical properties and governing laws directly from visual observations~\citep{li2023nvfi,cao2024neuma,
jiang2025phystwin,lin2026visionlaw,kaneko2024improving,ma2022risp,liang2024real,
zheng2024differentiable,le2025pixie}.
However, different physical parameters can explain the same observation while producing different responses to new interactions.
\model{} addresses this ambiguity by learning a representation of physical behavior through cross-interaction prediction.

\paragraph{Differentiable physics and deformable manipulation.}
Differentiable simulation enables physical systems to be optimized through gradients, with applications ranging from continuum mechanics and contact dynamics to cutting and cloth
simulation~\citep{hu2019difftaichi,geilinger2020add,heiden2021disect,qiao2021differentiable,
liang2019differentiable,li2022diffcloth}. Physics-informed neural networks provide a complementary approach by incorporating
governing equations into learning~\citep{raissi2019physics}. In deformable object manipulation, prior work has explored
long-horizon planning and control~\citep{huang2021plasticinelab,shi2023robocook,
shi2024robocraft}, as well as learning reusable models of physical interactions
~\citep{chen2022virtual}. Advances in continuum simulation have further enabled the modeling of diverse materials and their
interactions with rigid bodies~\citep{sulsky1995application,jiang2016material,stomakhin2013material,
hu2018moving}. Our work builds on differentiable physics to infer object-specific physical behavior from a single observed sequence and predict responses to novel interactions.

\paragraph{Learned dynamics for deformable objects.}
Learning dynamics from data offers an alternative to explicitly modeling complex physical systems.
Graph neural networks have been widely used to learn local interactions among particles and mesh vertices~\citep{li2018learning,pmlr-v119-sanchez-gonzalez20a,pfaff2020learning}, while latent dynamics models enable efficient prediction in compact state spaces~\citep{li2024deformnet}.
Prior work has also explored learning physical representations from interactions without explicit supervision of material properties~\citep{xu2019densephysnet}.
Our work builds on this idea by learning to infer how a deformable object will respond to new interactions from a single observed motion sequence.

\paragraph{Neural coordinates and dynamic scenes.}
A central challenge in modeling deformable objects is finding a compact representation of their motion.
Reduced-order simulation addresses this challenge by representing high-dimensional deformations with a small set of generalized coordinates~\citep{chen2022crom,wang2024neural}.
More recently, NeuROK learns a generalizable kinematic space that captures plausible deformations across diverse object categories~\citep{geng2026neurok}.
Related advances in neural representations have enabled continuous surface reconstruction~\citep{erler2020points2surf,ma2020neural}, dynamic scene modeling with neural radiance fields~\citep{pumarola2020d,
park2021nerfies,park2021hypernerf,xian2020space,wang2023flow}, efficient spatiotemporal representations~\citep{attal2023hyperreel,li2023dynibar,yu2023dylin}, and dynamic Gaussian representations~\citep{yang2024real,wu20244d,
yang2024deformable,luiten2024dynamic,stearns2024dgmarbles,kratimenos2024dynmf,yu2023cogs}.
A learned kinematic space describes the shapes an object can assume. Our problem is to determine which path through this space the object will follow under a prescribed load. We condition this path on a previous interaction with the same object.

\begin{figure*}[!t]
\centering
\includegraphics[width=0.78\textwidth]{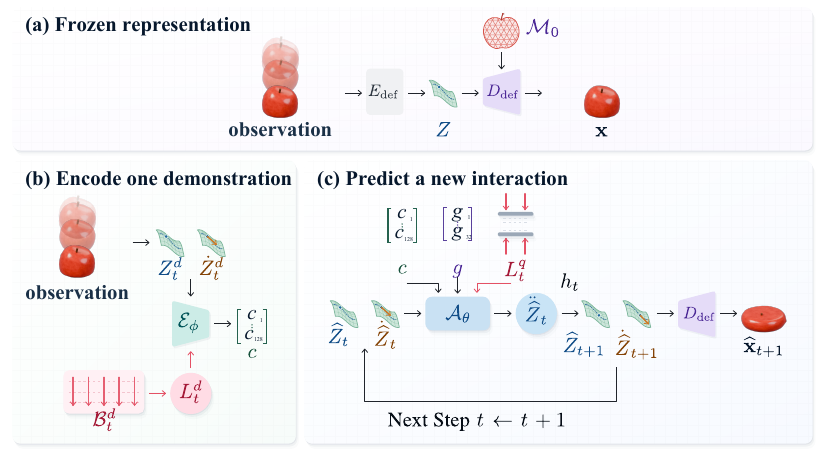}

\caption{\textbf{Demonstration-conditioned dynamics.} A frozen representation encodes
observed deformation. An encoder summarizes the demonstration and its loading. The
query predictor uses that dynamics context with the current state and loading to advance local
deformation, and the decoder recovers the deformed surface.}

\label{fig:pipeline}
\end{figure*}

\paragraph{Generative and physics-guided 4D.}
Recent advances in generative modeling have enabled the synthesis of diverse 3D objects~\citep{poole2022dreamfusion,lin2023magic3d,
wang2023prolificdreamer,liu2023zero,tang2024dreamgaussian,kerbl3Dgaussians} and their extension to dynamic 4D content~\citep{ling2024align,jiang2024consistent4d,
bahmani20244d,ren2023dreamgaussian4d,yin20234dgen,zeng2024stag4d,bahmani2024tc4d,
wu2025cat4d,liang2024diffusion4d,helix4d2026,sabathier2026actionmesh,xie2025sv4d,
liang2026comp4d,feng2025gaussian}.
The physical plausibility of generated motion has also received increasing attention~\citep{huang2024vbench,duan2025worldscore}.
To improve physical realism, recent approaches incorporate physical simulators into 3D generation and animation~\citep{xie2024physgaussian,feng2024pie,
zhong2024reconstruction,shao2024gausim,lin2025omniphysgs}, leverage motion priors from pretrained video models~\citep{zhang2024physdreamer,liu2024physics3d,huang2025dreamphysics}, or guide generation through visual and language inputs~\citep{li2024generative,liu2024physgen,qiu2024language,fu2024sync4d,
wang2026physctrl,Wu_2025_ICCV}.
Beyond generating plausible motion, we seek to predict how a particular object will respond to new physical interactions based on its observed behavior.

\section{Overview}
\label{sec:problem}

\subsection{Problem Formulation}
We consider a deformable object with reference mesh $\mathcal M_0$. We observe a demonstration $\mathcal D=\{(\mathbf x_t^d,\mathcal B_t^d)\}_{t=0}^{T_d}$, where $\mathbf x_t^d$ collects the world positions of the observed points and $\mathcal B_t^d$ specifies the applied loads and boundary conditions. Our goal is to predict the motion of the same object in a new interaction, which we call the query. For the query, we are given the initial state $s_0^q$ and the prescribed controls $\mathcal B^q$.

The encoder $\mathcal E_\phi$ infers an object-specific dynamics context $c$ from the demonstration. Given $c$, the reference mesh, the initial state and the prescribed controls, the forward model $\mathcal G_\theta$ predicts the point trajectories $\widehat{\mathcal T}^q=\{\widehat{\mathbf x}_t^q\}_{t=1}^{T_q}$ for the new interaction.
\begin{equation}
\begin{aligned} c&=\mathcal E_\phi(\mathcal D),\\
 \widehat{\mathcal T}^q&=\mathcal G_\theta(\mathcal M_0,s_0^q,\mathcal B^q;c).\end{aligned}
 \label{eq:task}
\end{equation}
For a given demonstration, we evaluate $\mathcal E_\phi$ once. Changing the query controls changes the forces acting on the predicted surface, while $c$ remains fixed. The query may therefore differ from the demonstration in both duration and type of interaction.

The information required from a demonstration depends on the query. Consider two objects with the same reference shape and identical demonstrations. Given the same query, a deterministic predictor produces a common trajectory $Y$. If the true trajectories are $A$ and $B$, then
\begin{equation}\label{eq:ambiguity}
 \frac{\|Y-A\|_F^2+\|Y-B\|_F^2}{2}
 \geq \frac{\|A-B\|_F^2}{4}.
\end{equation}
Equality holds at $Y=(A+B)/2$. The two objects can thus share a context for any query on which their responses agree. A query that separates their responses requires additional information to predict both motions exactly.

\subsection{Proposed Solution}
For example, the amount of compression under a known force provides information about the deformation of an object upon impact. The time of impact, however, depends on the initial height and velocity of the falling object. We can thus condition the prediction of a drop on a press without aligning the two motions in time.

We train on pairs of simulated interactions that share the same reference geometry and constitutive parameters. In this example, we infer the dynamics context $c$ from the press and initialize the prediction at release. We use the same $c$ throughout the fall and subsequent contact, comparing the predicted motion with the simulated drop at the query time stamps.

Fig.~\ref{fig:pipeline} illustrates the two stages. We first learn coordinates in which to represent the local shape of an object (Sec.~\ref{sec:representation}). We then infer $c$ from the evolution of these coordinates under the observed loading and use it to predict their evolution under a new interaction (Sec.~\ref{sec:dynamics}).

\begin{figure*}[!t]
\centering
\includegraphics[width=0.86\textwidth]{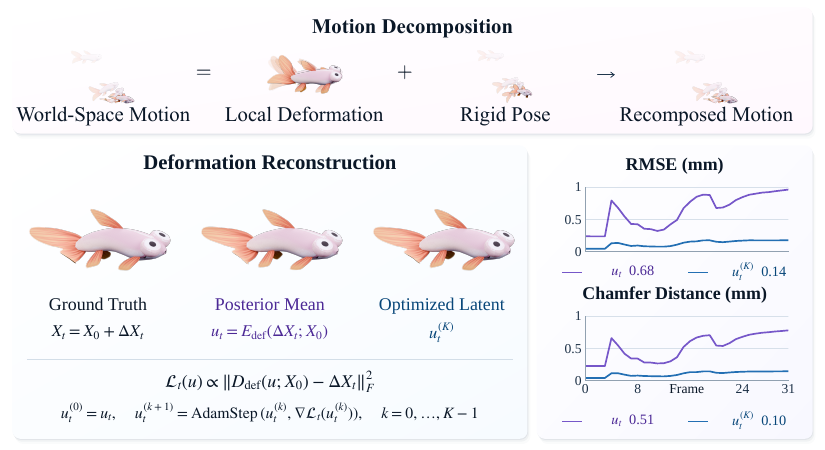}
\caption{\textbf{Deformation reconstruction.} On a held-out fish, we compare the posterior mean with a latent code optimized for each frame. The curves show point RMSE and Chamfer distance to the simulated surface.}
\label{fig:compact-coordinates}
\end{figure*}

\section{Method}
\subsection{Learning a Deformation Representation}
\label{sec:representation}

\subsubsection{Object-Local Deformation}
An object can translate and rotate substantially while changing its shape only slightly. We first align each observation to the reference mesh with a rigid transformation (Fig. 3). We use the same center $\mathbf o$ and length scale $\ell$ for all frames. Let $X_0\in\mathbb R^{n\times3}$ denote the normalized reference samples and $X_t$ their aligned positions at time $t$. A local point $\mathbf x_{t,i}$ has world position $\mathbf x^{\rm world}_{t,i}=R_t(\ell\mathbf x_{t,i}+\mathbf o)+\mathbf r_t$. The displacement field $\Delta X_t=X_t-X_0$ describes the remaining change in shape.

The choice of a common scale matters even for a simple deformation. If an object expands uniformly, normalizing each frame by its own size would map the expanded surface back to its original shape. With $\ell$ fixed, the outward motion remains in $\Delta X_t$, while a rigid translation of the object is absorbed by $\mathbf r_t$.

\subsubsection{Model Architecture}
A given reference geometry admits a range of possible deformations. As in NeuROK~\citep{geng2026neurok}, we condition the deformation space on the reference geometry. We use separate encoders for the information shared by these deformations and the motion observed in an individual frame.

\paragraph{Geometry-conditioned prior.} Given $X_0$, the prior encoder predicts a center $m(X_0)$ in the space of deformation codes. We train it using deformations that share the same rest mesh.

\paragraph{Deformation encoder.} We associate each reference sample with its displacement and encode these pairs into a Gaussian posterior. The encoder predicts a mean and a log variance for each of the 32 channels of 128 tokens. We sample a code during training and use the posterior mean $u_t$ to represent an observed frame.

\paragraph{Displacement decoder.} Given a deformation code, the decoder predicts a displacement at each query point on $\mathcal M_0$. Two points that are close in space may lie on different parts of the surface. Before the final decoder block, we therefore use mesh connectivity to gather features from the neighbors of each query point. A linear layer maps the resulting feature to a 3D displacement. Appendix C details the attention update.

For example, points on adjacent layers of a folded surface can be close in space yet far apart along the mesh. At a vertex, we attend to up to eight of its one-ring neighbors. At a point sampled inside a triangle, we attend to the three vertices of that triangle. In both cases, attention weights the differences between the neighboring features and the feature at the query point.

\subsubsection{Rest-Relative Coordinates}
For dynamics, we require a state that decodes exactly to the reference mesh at rest. The center of a group of deformations need not describe the undeformed object. We obtain a reference code by applying the posterior mean encoder $E_{\mathrm{def}}$ to zero displacement and express each observed code relative to it.
\begin{equation}
\begin{aligned}Z_{\mathrm{ref}}&=E_{\mathrm{def}}(0;X_0),\\ u_t&=E_{\mathrm{def}}(\Delta X_t;X_0),\\ Z_t&=u_t-Z_{\mathrm{ref}} .\end{aligned}
\label{eq:rest-token-encode}
\end{equation}
We evaluate the decoder twice at the same reference queries, once with the predicted code and once with the reference code. For brevity, we write the expression at $X_0$ and suppress the mesh adjacency.
\begin{equation}
\widehat X_t=X_0+D_{\mathrm{def}}(Z_{\mathrm{ref}}+\widehat Z_t;X_0)-D_{\mathrm{def}}(Z_{\mathrm{ref}};X_0).
\label{eq:rest-token-decode}
\end{equation}
Setting $\widehat Z_t=0$ cancels both decoder outputs. We evolve all $128\times32$ coordinates.

\subsection{Demonstration-Conditioned Dynamics}
\label{sec:dynamics}

\subsubsection{Physical Loading}
A uniform acceleration can move an entire object without changing its shape. To describe the part of the loading that varies across the object, we fit a rigid acceleration field to the applied accelerations in the body frame. Let $\mathbf b_i$ be a centered point position, $\bar{\mathbf a}$ the mean acceleration, and $\boldsymbol\alpha$ the fitted angular acceleration. The residual at point $i$ is
\begin{equation}\label{eq:residual-load}
 \mathbf a_i^{\rm def}=\mathbf a_i-\bar{\mathbf a}-\boldsymbol\alpha\times\mathbf b_i .
\end{equation}
We associate this residual with the point position and the local boundary conditions. Learned queries attend to the resulting observations to form load tokens $L_t\in\mathbb R^{128\times32}$. The rigid-body solver retains the full forces when computing the net force and torque.

For instance, gravity contributes the same acceleration at every point of a freely falling object. Its contribution to $\mathbf a_i^{\rm def}$ vanishes, even as the object gains speed. As soon as part of the surface touches the ground, the points in contact can decelerate much faster than the rest of the object. The residual field then describes how this acceleration varies across the surface.

\subsubsection{Inferring Physical Behavior}
A deformation observed while the load is increasing may also occur as the object recovers after release. We therefore encode both the deformation and its velocity. At each frame, we combine $Z_t$, $\dot Z_t$ and $L_t$ with the reference tokens, object scale and rigid motion. Spatial attention mixes information across the object. We pool the resulting features over tokens and use a GRU to aggregate the frame sequence into a single vector $c$.

The location of contact can vary across interactions. For example, the demonstration may involve pressing one end of an object, while the query applies a force to the opposite end. We share the context $c$ across all deformation tokens and model the temporal evolution of each token conditioned on $c$.

\subsubsection{Predicting Deformation}
During a query, $c$ is fixed and the load varies with the interaction. We condition each token's history on $c$ and apply causal temporal attention. In Fig. 2, $g$ denotes a reference token and $\mathcal A_\theta$ denotes the predictor. A shared readout predicts the token acceleration $\widehat{\ddot Z}_t$. For an interval $h_t=\tau_{t+1}-\tau_t$, we update velocity before position.
\begin{equation}
\begin{aligned}\widehat{\dot Z}_{t+1}&=\widehat{\dot Z}_t+h_t\widehat{\ddot Z}_t,\\
\widehat Z_{t+1}&=\widehat Z_t+h_t\widehat{\dot Z}_{t+1}.\end{aligned}\label{eq:integration}
\end{equation}
\subsubsection{Rigid Motion and Contact}
The same local deformation can lead to different contact forces depending on the pose of the object. Conversely, a change in shape alters the points at which contact occurs and the moment arms of the applied forces. We couple the two updates through the current world-space surface.

Let $\mathbf p_t$ denote the weighted centroid and $\mathbf f_i$ the sum of the external and contact forces on point $i$. We advance the global motion using the resultant force $\mathbf F$ and torque $\boldsymbol\tau$ about the centroid.
\begin{equation}\label{eq:resultant}
 \mathbf F=\sum_i\mathbf f_i,\qquad
 \boldsymbol\tau=\sum_i(\mathbf x^{\rm world}_{t,i}-\mathbf p_t)\times\mathbf f_i .
\end{equation}
Within a deformation interval, the rigid solver updates the pose over shorter time steps. At each substep, it recomputes contact using the current world positions and velocities. At the next frame, we combine the new pose with the decoded local shape. This surface determines the loading for the next prediction (Appendix B).

\subsubsection{Training}
We infer $c$ from the demonstration and compare the predicted query motion with the corresponding simulated motion. The deformation encoder and decoder are fixed. We differentiate through the decoder so that errors measured on the surface can train the acceleration predictor. We combine three losses,
\begin{equation}
 \mathcal L_{\rm dyn}=\mathcal L_{\rm surface}+
 \lambda_z\mathcal L_{\rm tokens}+\lambda_v\mathcal L_{\rm velocity}.
 \label{eq:dynamics-loss}
\end{equation}
The first term measures the error of decoded points. The second directly supervises the state that the predictor advances. The third compares motion over consecutive frames. Starting from the initial query state, we feed each predicted deformation back into the model to predict the next.

The decoder determines how a change in the deformation coordinates moves the surface. Let $F$ denote the map in Eq.~(\ref{eq:rest-token-decode}) for fixed reference points, and let $J_z$ be its Jacobian at a state $z$, with the tokens and point positions written as vectors. At a differentiable state, a small perturbation $v$ gives
\begin{equation}\label{eq:decoder-metric}
 \|F(z+v)-F(z)\|_2^2
 = v^\top J_z^\top J_z v + o(\|v\|_2^2).
\end{equation}
Two perturbations of equal length can therefore induce very different surface motions. Direct supervision of the tokens also constrains directions along which the decoded surface changes little.

During training, we compute the forces and boundary conditions using the recorded rigid motion. When simulating the motion of the object, we update the contact forces on the predicted surface. For example, given the trajectory of a moving plate, the onset of contact depends on both the shape and the pose of the object (Appendix~\ref{apx:algo}).

\begin{figure*}[!t]
\centering
\footnotesize
\setlength{\tabcolsep}{1.3pt}
\newlength{\qualwidth}
\setlength{\qualwidth}{0.130\linewidth}
\newcommand{\qualframe}[1]{%
  \pdfximage attr {/Mask [192 255 192 255 192 255]} {figures/qualitative/#1.png}%
  \raisebox{-0.5\qualwidth}{\makebox[\qualwidth][l]{%
    \rlap{\color{white}\rule{\qualwidth}{\qualwidth}}%
    \raisebox{0.1875\qualwidth}{\resizebox{\qualwidth}{!}{\clipbox{16bp 0pt 16bp 0pt}{\hbox{\pdfrefximage\pdflastximage}}}}}}}
\newcommand{\qualdemo}[1]{%
  \pdfximage attr {/Mask [192 255 192 255 192 255]} {figures/qualitative/#1.png}%
  \raisebox{-0.5\qualwidth}{\resizebox{\qualwidth}{!}{\clipbox{130bp 0pt 130bp 0pt}{\hbox{\pdfrefximage\pdflastximage}}}}}
\newcommand{\qualtime}{%
  \resizebox{\dimexpr3\qualwidth+4\tabcolsep\relax}{!}{%
    \begin{picture}(300,15)
      \color{black!65}\linethickness{0.6pt}
      \put(10,8){\vector(1,0){280}}
    \end{picture}%
  }%
}
\begin{tabular}{@{}lccc@{\hspace{7pt}}ccc@{}}
 & \multicolumn{3}{c}{\textbf{Strawberry}} & \multicolumn{3}{c}{\textbf{Bread}} \\
 & \multicolumn{3}{c}{\qualtime} & \multicolumn{3}{c}{\qualtime} \\
\smash{\rlap{\hspace{-3pt}\raisebox{-0.5\height}{\color[RGB]{244,249,253}\rule{\dimexpr6\qualwidth+0.157\linewidth\relax}{\qualwidth}}}}%
Demo & \qualdemo{crossload-strawberry-demo-t000} & \qualdemo{crossload-strawberry-demo-t008} & \qualdemo{crossload-strawberry-demo-t020} & \qualdemo{crossload-bread-demo-t000} & \qualdemo{crossload-bread-demo-t012} & \qualdemo{crossload-bread-demo-t024} \\\noalign{\vskip 2pt}
MPM reference & \qualframe{strawberry-gt-t000} & \qualframe{strawberry-gt-t070} & \qualframe{strawberry-gt-t310} & \qualframe{bread-gt-t000} & \qualframe{bread-gt-t144} & \qualframe{bread-gt-t310} \\\noalign{\vskip 2pt}
\shortstack[l]{\model{}\\prediction} & \qualframe{strawberry-ours-t000} & \qualframe{strawberry-ours-t070} & \qualframe{strawberry-ours-t310} & \qualframe{bread-ours-t000} & \qualframe{bread-ours-t144} & \qualframe{bread-ours-t310} \\
\end{tabular}
\captionsetup{skip=3pt}
\caption{\textbf{Cross-interaction prediction.} The middle and bottom rows show the simulation and an earlier prediction at matching times in the new interaction.}
\label{fig:qualitative-load-transfer}
\vspace{-5pt}
\end{figure*}
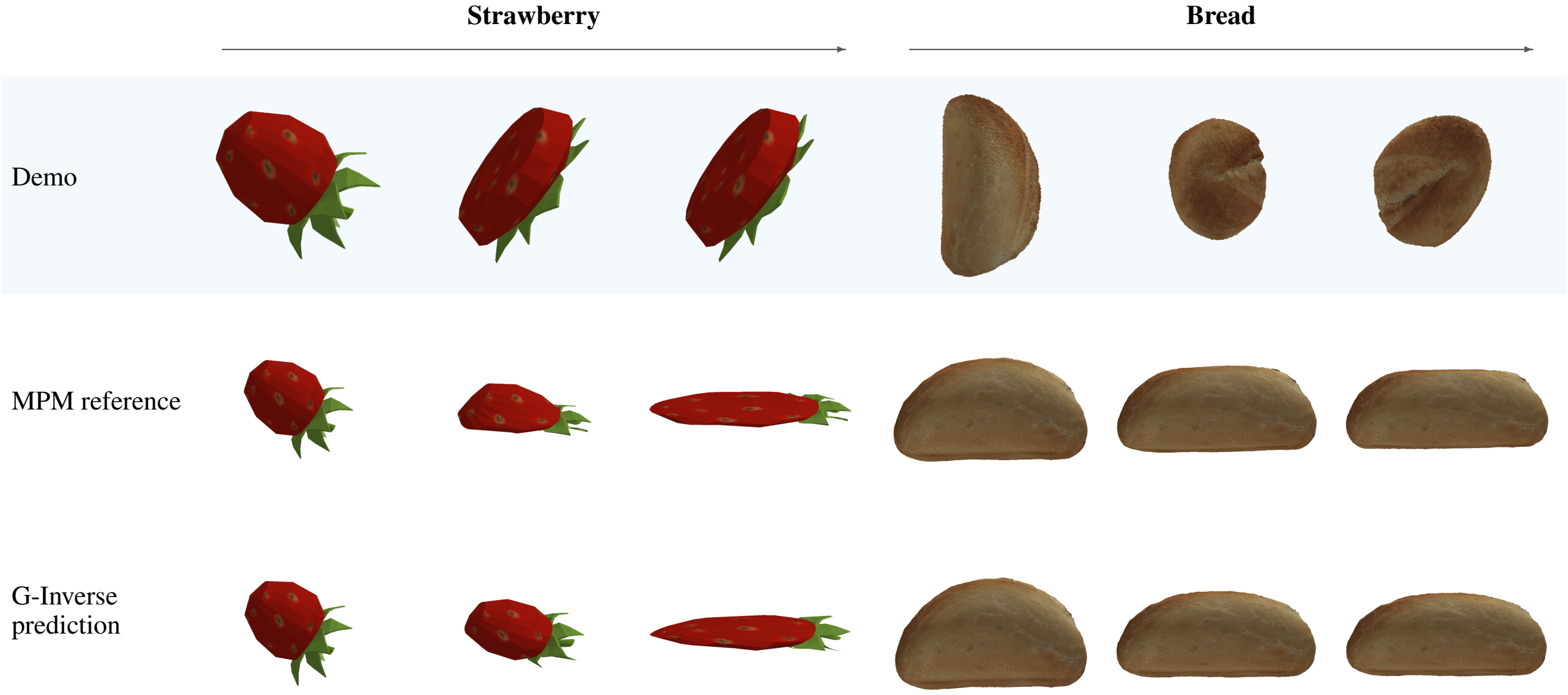

\section{Experiments}
\label{sec:experiments}

\subsection{Training details}
We train on pairs of reference and deformed surfaces from MPM simulations, PartNet-Mobility and PokeFlex. For each pair, we sample the same material points on the two surfaces. This gives a displacement target even when the tessellation varies across objects.

Consider several observations of the same reference mesh. The posterior encoder sees which deformation occurred in each observation, whereas the prior encoder sees the same geometry in every case. We train the prior to predict the average of the posterior means in the group. We stop the gradient through this average so that the center loss cannot pull the individual codes toward one another. The reconstruction loss trains the posterior encoder and decoder. We give the sampling procedure and the full objective in Appendix C.

\paragraph{Surface and edge supervision.} Two neighboring vertices may travel a considerable distance together while the edge between them changes very little. To measure how well the decoder captures this relative motion, we sample edges on the reference mesh during mesh fine-tuning. Let $\mathbf e_i$ be the displacement error at vertex $i$. The error in the deformed edge vector from $i$ to $j$ is
\begin{equation}\label{eq:edge-error}
 (\widehat{\mathbf x}_j-\widehat{\mathbf x}_i)
 -(\mathbf x_j-\mathbf x_i)=\mathbf e_j-\mathbf e_i .
\end{equation}
A common offset at the two endpoints cancels in this difference. We therefore supervise both the individual displacements and their differences along the sampled edges.

\subsection{Deformation Representation}
We evaluate the ability of our learned representation to reconstruct different deformations of the same object. Given a reference mesh and a deformed mesh, we encode the displacements of sampled surface points and use the posterior mean to reconstruct the deformation at independently sampled points.

For quantitative evaluation, we measure the errors in point displacements and relative displacements along mesh edges (Appendix~\ref{apx:eval}). We infer the deformation code in a single forward pass. In Fig.~3, we initialize the latent code with the posterior mean and optimize it for each frame with the decoder fixed.

\paragraph{Results.} For the base decoder, increasing the training set from 100 to 2,400 trajectories reduces the reconstruction loss by a factor of ten on the same 424 held-out geometries (Tab.~\ref{tab:token-reconstruction}). The mesh decoder attains the lowest loss. It also uses more training data, so this comparison measures the combined effect of the data and the changes to the decoder and its supervision.

Both point RMSE and Chamfer distance decrease in every frame. The decoder can thus represent a closer approximation to the observed motion than the one obtained directly from the posterior mean.

\begin{table}[!t]
\centering
\footnotesize
\setlength{\tabcolsep}{4pt}
\caption{\textbf{Quantitative comparison on simulated deformations.} We report mean errors in mm over 160 queries.}
\label{tab:dynamics-baselines}
\begin{tabular*}{\linewidth}{@{\extracolsep{\fill}}lccc}
\toprule
& CD $\downarrow$ & Corr. $\downarrow$ & EPE $\downarrow$ \\
\midrule
Surface-GNS~\citep{pmlr-v119-sanchez-gonzalez20a} & 15.32 & 32.85 & 4.48 \\
NeuROK~\citep{geng2026neurok} & 6.75 & 13.60 & 1.68 \\
\model{} (ours) & \textbf{5.92} & \textbf{9.64} & \textbf{1.04} \\
\bottomrule
\end{tabular*}
\end{table}

\subsection{Cross-Interaction Prediction}
We evaluate the generalization of \model{} to novel interactions. Given a demonstration of an object undergoing one interaction, we predict its deformation under a different interaction. We use 160 pairs of MPM simulations, each with the same geometry and material within the pair. Both trajectories are held out. The test set consists of 80 geometries seen during dynamics training and 80 unseen geometries.

\paragraph{Baselines.} We compare with Surface-GNS, which uses the demonstration, and NeuROK~\citep{geng2026neurok}, which does not require a demonstration. To evaluate deformation independently of rigid motion, we provide all methods with the ground-truth rigid poses and the same external accelerations reconstructed on the ground-truth surface. We remove the rigid components of these accelerations in the object frame (Appendix~\ref{apx:eval}).

\paragraph{Metrics.} We rigidly align each predicted shape to the ground truth and compute the Chamfer distance (CD) between the two surfaces. Given point correspondences, we also evaluate the position error (Corr.) of the same material points and the end-point error (EPE) of their displacements between consecutive frames.

\paragraph{Results.} As shown in Tabs.~\ref{tab:dynamics-baselines} and~\ref{tab:sim-extra}, \model{} achieves the lowest error on all six metrics averaged over the 160 simulated queries. The improvement extends from reconstructing the surface at each frame to tracking the same material points throughout the motion.

\begin{table}[!htb]
\centering
\footnotesize
\setlength{\tabcolsep}{4pt}
\caption{\textbf{Quantitative comparison on real data.} We report world-space RMSE in mm. PhysTwin ranks first on its own dataset (score omitted).}
\label{tab:external-endpoints}
\begin{tabular*}{\linewidth}{@{\extracolsep{\fill}}lcc}
\toprule
& Deform360 $\downarrow$ & PhysTwin $\downarrow$ \\
\midrule
PhysTwin (CMA)~\citep{jiang2025phystwin} & 41.31 & --- \\
AdaptiGraph~\citep{zhang2024adaptigraph} & 16.92 & 27.78 \\
Surface-GNS~\citep{pmlr-v119-sanchez-gonzalez20a} & 67.03 & 79.30 \\
NeuROK~\citep{geng2026neurok} & 13.26 & 30.45 \\
\model{} (ours) & \textbf{10.24} & 21.45 \\
\bottomrule
\end{tabular*}
\end{table}

\begin{figure*}[!t]
\centering
\begin{minipage}{0.68\textwidth}
\centering
\includegraphics[width=\linewidth]{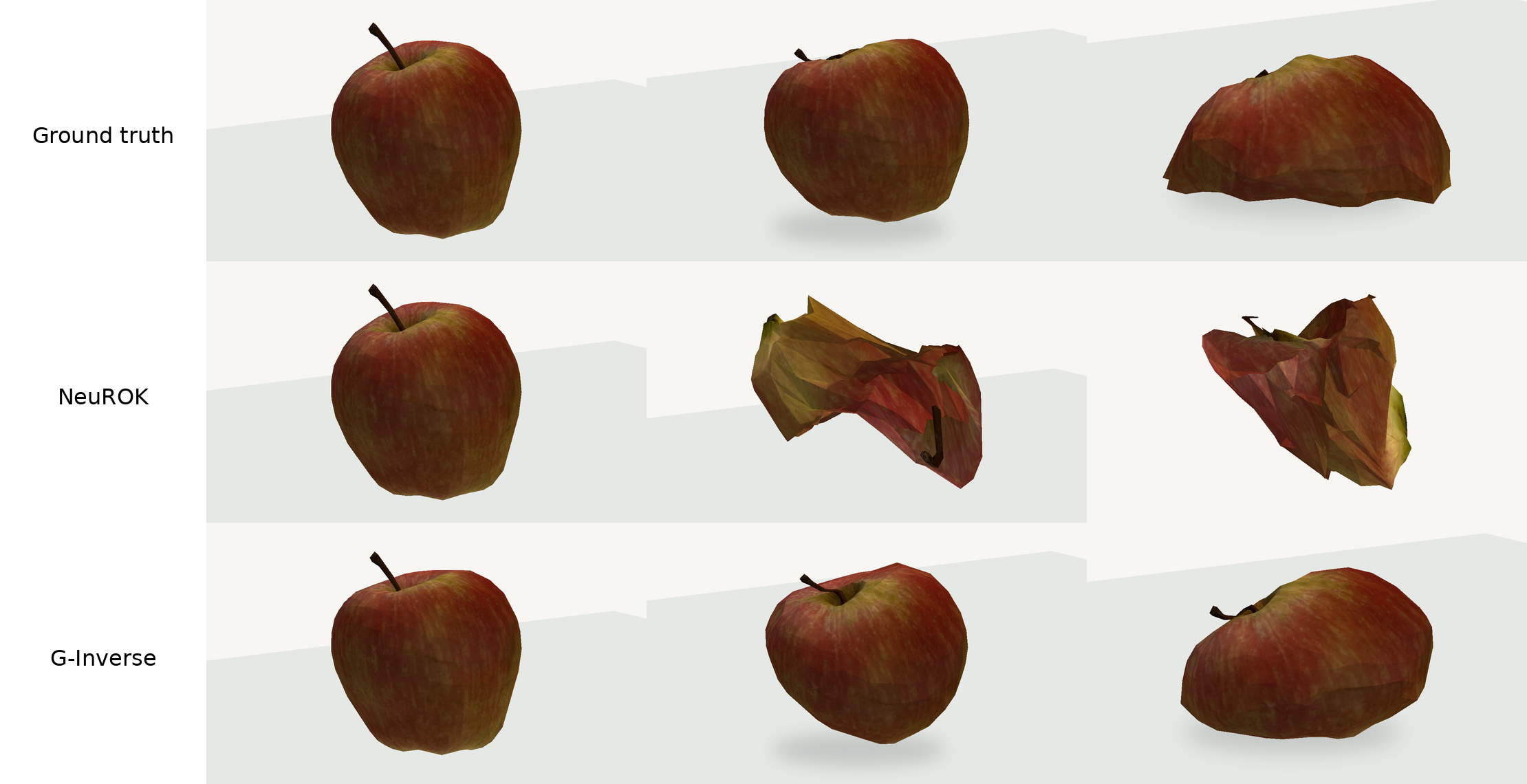}\par
\nointerlineskip
\makebox[\linewidth][l]{%
\makebox[0.135135\linewidth][c]{\scriptsize GNS}%
\raisebox{-0.5\height}{\includegraphics[width=0.288288\linewidth]{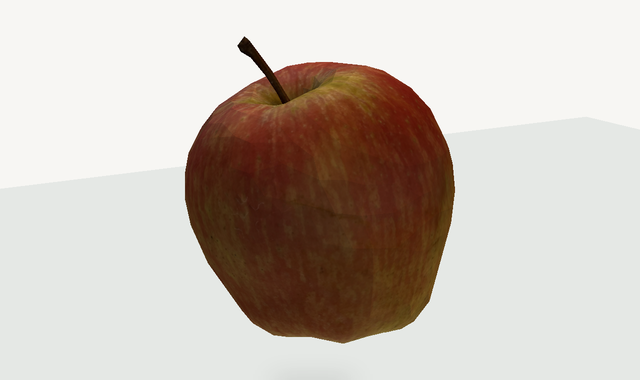}}%
\raisebox{-0.5\height}{\includegraphics[width=0.288288\linewidth]{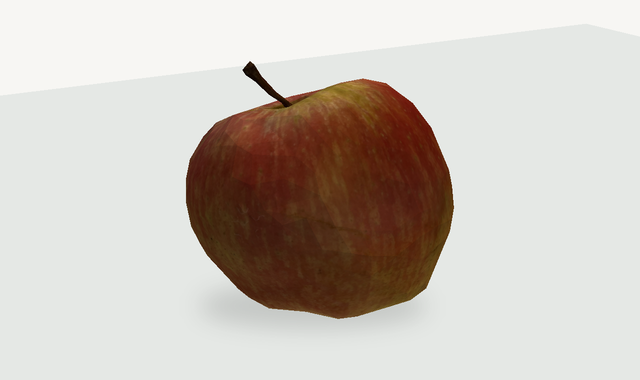}}%
\raisebox{-0.5\height}{\includegraphics[width=0.288288\linewidth]{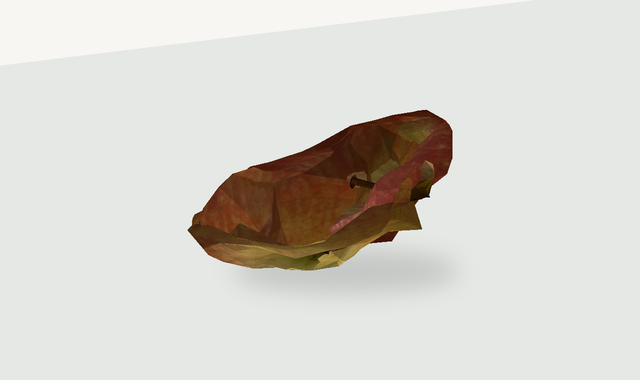}}%
}
\end{minipage}
\captionsetup{skip=3pt}
\caption{\textbf{Qualitative comparison on the apple.} We show the simulation and earlier predictions of NeuROK, \model{} and GNS at the same times. The NeuROK results in this figure and Tab.~\ref{tab:dynamics-baselines} use different solvers.}
\label{fig:qualitative-generalization}
\end{figure*}

\subsection{Prediction from Real Observations}
We further evaluate two aspects of our framework on real-world observations. Given a demonstration of an object undergoing physical interaction, can we predict its response to a different interaction? Can we also predict the subsequent motion of the object from a partially observed trajectory? We study the former on Deform360~\citep{li2026deform360massivemultiviewvisuotactile} and the latter on PhysTwin~\citep{jiang2025phystwin}.

We evaluate all predictions in world coordinates, retaining the rigid motion of the object. We use the same observations for all methods and reserve future observations for evaluation. In Tab.~\ref{tab:real-shape}, we also compare nearest neighbors in each frame, entire tracks and corresponding points.

\paragraph{Results.} \model{} achieves the lowest error on all six metrics on Deform360 (Tabs.~\ref{tab:external-endpoints} and~\ref{tab:real-shape}), where the demonstration and the query come from different recordings of the same object. For motion continuation on the 21 full-length PhysTwin sequences, \model{} achieves the lowest EPE and velocity RMSE without fitting physical parameters to the observed sequence.

\subsection{Analysis}
\paragraph{Effect of different interactions.} Consider a tangential displacement along a surface. Even if the predicted point remains on the surface, it may be far from its corresponding material point. In the limiting case, permuting the points leaves the Chamfer distance unchanged but can change every correspondence. On both seen and unseen geometries, the gap between CD and Corr. is largest for paired jets and smallest for a uniform gust (Tab.~\ref{tab:interactions}).

The relative magnitude of the errors also depends on the quantity being measured. For instance, on both splits, the point displacements between consecutive frames have larger errors for drops than for presses, while the positions of the corresponding points have larger errors for presses. An error in the timing of impact can affect the displacement over a short interval even when the object subsequently recovers its shape. Figs.~\ref{fig:qualitative-load-transfer} and~\ref{fig:qualitative-generalization} illustrate deformations at different stages of the motion in earlier simulations.

\begin{table}[!t]
\centering
\scriptsize
\setlength{\tabcolsep}{2pt}
\caption{\textbf{Deformation errors by interaction.} We report the same metrics as in Tab.~\ref{tab:dynamics-baselines} on seen and unseen geometries.}
\label{tab:interactions}
\begin{tabular*}{\linewidth}{@{\extracolsep{\fill}}lcccccc}
\toprule
& \multicolumn{3}{c}{Seen} & \multicolumn{3}{c}{Unseen} \\
\cmidrule(lr){2-4}\cmidrule(l){5-7}
Interaction & CD $\downarrow$ & Corr. $\downarrow$ & EPE $\downarrow$ & CD $\downarrow$ & Corr. $\downarrow$ & EPE $\downarrow$ \\
\midrule
Drop & 6.20 & 9.86 & 1.77 & 5.17 & 8.66 & 1.54 \\
Press & 7.88 & 13.46 & 1.57 & 7.01 & 12.13 & 1.39 \\
Paired jets & 14.74 & 23.22 & 1.51 & 9.88 & 16.78 & 1.14 \\
Shear & 3.32 & 5.58 & 0.73 & 2.36 & 3.60 & 0.44 \\
Uniform gust & 1.63 & 2.00 & 0.19 & 0.99 & 1.10 & 0.09 \\
\midrule
All & 6.75 & 10.82 & 1.15 & 5.08 & 8.46 & 0.92 \\
\bottomrule
\end{tabular*}
\end{table}

\paragraph{Generalization to unseen geometries.} We use the same distribution of demonstration and query interactions for the two sets of geometries. For each metric in Tab.~\ref{tab:interactions}, the five interactions exhibit the same ordering of errors on seen and unseen geometries. Since the two sets contain different objects, the absolute errors also depend on the deformations of the objects in each set.

\paragraph{Local deformation.} We further evaluate the response to an impact on Contact-Force and to a moving probe on PokeFlex (Tab.~\ref{tab:contact-tests}). For \model{} on PokeFlex, the distance near the contact region is larger than the average distance over the surface. The local measurement captures errors that affect only a small part of the object.

\paragraph{Computational cost.} Tab.~\ref{tab:real-speed} compares the time required to process the demonstration and predict the motion. PhysTwin fits the physical parameters of each object, and AdaptiGraph selects a model and a material parameter using the demonstration. \model{} infers the dynamics context in a single forward pass. We can reuse this context to simulate different interactions with the same object without further optimization.

\section{Conclusion}
We have presented \model{}, a framework for predicting how a deformable object responds to new interactions. Our key contribution is a material-agnostic formulation of inverse physics that learns a transferable representation of object dynamics through cross-interaction prediction. \model{} infers this representation from observed motion and applied forces in a single forward pass, enabling simulation under novel physical conditions without test-time optimization.

\section*{Ethics Statement}
This work uses simulated trajectories and existing 3D animation assets to study deformation
prediction. Third-party assets and datasets retain their original licenses and attribution requirements.

\section*{Reproducibility Statement}
Code and evaluation splits will be released upon publication.

\section*{LLM Usage Statement}
OpenAI ChatGPT and Codex assisted with paper writing and coding.

\clearpage
{\small
\bibliographystyle{ieeenat_fullname}
\bibliography{references}
}

\clearpage
\appendix
\onecolumn
\setlength{\intextsep}{7pt plus 1pt minus 1pt}
{\centering\Large\bfseries Appendix\par}\medskip
\section*{Contents}
% Supplementary content for G-Inverse; included by supplement.tex.
\noindent\hyperref[apx:notation]{A. Notation}\dotfill\pageref{apx:notation}\par
\noindent\hyperref[apx:align]{B.1--B.2. Alignment and Loading}\dotfill\pageref{apx:align}\par
\noindent\hyperref[apx:pose]{B.3--B.4. Pose Integration and Contact}\dotfill\pageref{apx:pose}\par
\noindent\hyperref[apx:enc]{C.1--C.2. Representation Architecture}\dotfill\pageref{apx:enc}\par
\noindent\hyperref[apx:mesh]{C.3. Local Mesh Attention}\dotfill\pageref{apx:mesh}\par
\noindent\hyperref[apx:train]{C.4--C.5. Representation Training}\dotfill\pageref{apx:train}\par
\noindent\hyperref[apx:optim]{C.6. Optimization}\dotfill\pageref{apx:optim}\par
\noindent\hyperref[apx:dynapp]{D.1--D.2. Dynamics Model}\dotfill\pageref{apx:dynapp}\par
\noindent\hyperref[apx:algo]{D.3. Training and Inference}\dotfill\pageref{apx:algo}\par
\noindent\hyperref[apx:data]{E. Dataset Construction}\dotfill\pageref{apx:data}\par
\noindent\hyperref[apx:pairs]{E.4. Interaction Pairs}\dotfill\pageref{apx:pairs}\par
\noindent\hyperref[apx:eval]{F. Experimental Settings}\dotfill\pageref{apx:eval}\par
\noindent\hyperref[apx:tests]{G. Additional Analyses}\dotfill\pageref{apx:tests}\par
\noindent\hyperref[apx:discussion]{H. Qualitative Results}\dotfill\pageref{apx:discussion}\par
\noindent\hyperref[apx:limits]{I. Discussion}\dotfill\pageref{apx:limits}\par

\section{Notation}
\label{apx:notation}
\label{app:notation}

We use $d$ and $q$ for the demonstration and query, respectively. A hat denotes a prediction and a dot denotes a derivative with respect to physical time. The subscript in $X_0$ refers to the rest mesh. The initial query state $s_0^q$ can include deformation.

\begin{table}[H]
\centering
\normalsize
\setlength{\tabcolsep}{6pt}
\caption{Notation used in the paper.}
\begin{tabular}{lp{0.73\linewidth}}
\toprule
\textbf{Symbol} & \textbf{Meaning} \\\midrule
$\mathcal M_0$ & Reference mesh (vertices and faces). \\
$X_0,X_t$ & Normalized reference and aligned samples ($n\times3$). \\
$\Delta X_t$ & Local displacements ($n\times3$). \\
$\ell,\mathbf o$ & Reference length scale and center (m). \\
$R_t,\mathbf r_t$ & Local-to-world rotation and translation ($\mathrm{SO}(3)$, m). \\
$\mathbf p_t$ & Weighted world centroid (m). \\
$\mathbf x_{t,i}^{\rm world}$ & World position of point $i$ (m). \\
$E_{\mathrm{def}},D_{\mathrm{def}}$ & Posterior mean encoder and displacement decoder. \\
$m(X_0)$ & Geometry-conditioned prior center ($128\times32$). \\
$u_t,Z_{\mathrm{ref}}$ & Observed and rest posterior means ($128\times32$). \\
$Z_t$ & Rest-relative state $u_t-Z_{\mathrm{ref}}$ ($128\times32$). \\
$\dot Z_t,\ddot Z_t$ & Token velocity and acceleration ($128\times32$). \\
$\mathcal N(i)$ & Indices of the neighbors of query $i$. \\
$\mathbf h_i$ & Local decoder feature ($512$). \\
$\mathbf a_i^{\rm def}$ & Residual acceleration before normalization ($\mathrm{m/s^2}$). \\
$L_t$ & Encoded loading ($128\times32$). \\
$\mathbf F,\boldsymbol\tau$ & Net force and torque (N, N\,m). \\
$\mathbf H,\boldsymbol\omega$ & Angular momentum and velocity ($\mathrm{kg\,m^2/s}$, rad/s). \\
$\tau_t,h_t$ & Frame time and step duration (s). \\
$\mathcal D,\mathcal B^d,\mathcal B^q$ & Demonstration and controls. \\
$s_0^q$ & Initial deformation and pose state. \\
$c$ & Dynamics context vector. \\
$\mathcal E_\phi,\mathcal G_\theta$ & Context encoder and forward model. \\
$\mathcal A_\theta$ & Token acceleration predictor. \\
\bottomrule
\end{tabular}
\end{table}
Mechanical units refer to physical quantities. With normalized masses, force, inertia and momentum share the same mass normalization.

\section{Formulation and Methodology}
\label{apx:align}
\label{app:coordinates}

\subsection{Alignment}
Let $\mathbf y_i^0=\ell\mathbf x_{0,i}+\mathbf o$ denote a reference point in local physical units and $\mathbf w_{t,i}$ its observed world position. We estimate the rigid motion by minimizing the weighted error of corresponding points over proper rotations and translations.
\begin{equation}\label{eq:alignment}\adjustbox{max width=\linewidth}{$\displaystyle 
 (R_t,\mathbf r_t)=\arg\min_{R\in\mathrm{SO}(3),\,\mathbf r\in\mathbb R^3}
 \sum_i m_i\|\mathbf w_{t,i}-R\mathbf y_i^0-\mathbf r\|_2^2 .
$}\end{equation}
Inverting this transformation gives $\mathbf x_{t,i}=[R_t^\top(\mathbf w_{t,i}-\mathbf r_t)-\mathbf o]/\ell$. We keep the reference scale fixed. Recomputing the scale from each observation would remove part of the deformation, for instance when the object expands uniformly.

\subsection{Rigid Acceleration Field}
For the sampled load features, let $\mathbf b_i$ be the local position relative to the sample mean and let $\mathbf a_i$ be the applied acceleration in the same frame. A uniform translation contributes the mean $\bar{\mathbf a}$. We estimate the angular component by fitting the residual field with a regularized least-squares problem.
\begin{equation}\label{eq:angular-fit}\adjustbox{max width=\linewidth}{$\displaystyle 
 \min_{\boldsymbol\alpha}\ \frac1n\sum_i
 \|(\mathbf a_i-\bar{\mathbf a})-\boldsymbol\alpha\times\mathbf b_i\|_2^2
 +\epsilon\|\boldsymbol\alpha\|_2^2 .
$}\end{equation}
The derivative with respect to $\boldsymbol\alpha$ gives a three-dimensional linear system. The matrix depends only on the current point positions.
\begin{equation}\label{eq:rigid-acceleration}\adjustbox{max width=\linewidth}{$\displaystyle 
 \left[\frac1n\sum_i(\|\mathbf b_i\|^2 I-\mathbf b_i\mathbf b_i^\top)+\epsilon I\right]\boldsymbol\alpha
 =\frac1n\sum_i\mathbf b_i\times(\mathbf a_i-\bar{\mathbf a}).
$}\end{equation}
Substitution into Eq. (\ref{eq:residual-load}) gives the feature passed to the load encoder. We estimate this field independently at each frame. We obtain the angular velocity for the pose update from angular momentum.

\subsection{World-Space Motion}
\label{apx:pose}
The translation of the local origin and the position of the centroid are generally different. For a decoded point $\mathbf y_i=\ell\widehat{\mathbf x}_i+\mathbf o$, let $\bar{\mathbf y}=\sum_i m_i\mathbf y_i/M$, with $M=\sum_i m_i$. Writing $\mathbf d_i=R(\mathbf y_i-\bar{\mathbf y})$, we obtain
\begin{equation}\label{eq:world-points}
\begin{gathered} \mathbf p=\mathbf r+R\bar{\mathbf y},\qquad \mathbf x^{\rm world}_i=\mathbf p+\mathbf d_i,\\
 \mathbf v_i=\dot{\mathbf p}+\boldsymbol\omega\times\mathbf d_i+
 R(\dot{\mathbf y}_i-\dot{\bar{\mathbf y}}).\end{gathered}
\end{equation}
We estimate local velocities by backward differences of successive decoded surfaces. With $\mathbf v_i^{\rm loc}=R(\dot{\mathbf y}_i-\dot{\bar{\mathbf y}})$, the angular momentum about the centroid decomposes as
\begin{equation}\label{eq:angular-momentum}\adjustbox{max width=\linewidth}{$\displaystyle 
 \begin{aligned}
 \mathbf H &=\sum_i m_i\,\mathbf d_i\times(\mathbf v_i-\dot{\mathbf p})
       =I_{\rm cur}\boldsymbol\omega+\mathbf H_{\rm loc},\\
 I_{\rm cur}&=\sum_i m_i(\|\mathbf d_i\|^2I-\mathbf d_i\mathbf d_i^\top),\\
 \mathbf H_{\rm loc}&=\sum_i m_i\,\mathbf d_i\times\mathbf v_i^{\rm loc}.
 \end{aligned}
$}\end{equation}
We solve $I_{\rm cur}\boldsymbol\omega=\mathbf H-\mathbf H_{\rm loc}$ using the current shape. Even in the absence of external torque, a change in shape can change the angular velocity through either term.

\subsection{Numerical Integration}
Over a rigid substep of duration $\delta$, the force and torque contribute impulses $\delta\mathbf F$ and $\delta\boldsymbol\tau$ to the linear and angular momenta. We update orientation with the exponential map on $\mathrm{SO}(3)$. For angular velocity in world coordinates the rotation update takes the form $R^+=\exp(\delta[\boldsymbol\omega]_\times)R$, where $[\boldsymbol\omega]_\times\mathbf d=\boldsymbol\omega\times\mathbf d$.

Contact can change between deformation updates as the rigid pose evolves. We therefore recompute world positions, velocities and contact forces at each rigid substep while holding local positions and velocities fixed. The MPM pose solver takes four substeps per token interval.

For real sequences, we use the recorded gripper motion in Deform360 and hand motion in PhysTwin (Appendix~\ref{app:real}).

\section{Learning the Deformation Representation}
\label{apx:enc}
\label{app:representation}

\subsection{Point and Token Features}
For each reference point, we concatenate its coordinates with their sine and cosine features at eight frequencies per axis. A linear map projects these features to 512 channels. The posterior uses the same construction on six scalars, comprising the displacement and the corresponding reference position.

Each encoder starts with 128 learned queries. At each stage, the queries exchange information through self-attention and attend to the embedded points through cross-attention. The prior and posterior have separate sets of queries and transformer weights. A single posterior tower predicts both the mean and the log variance through a joint projection.

\subsection{Decoding Surface Queries}
We project each latent token from 32 to 1,024 channels. The decoder maintains a set of reference features at the sampled surface points. In the mesh variant, each additional query reads from these reference features and from the latent tokens. The same code can therefore be evaluated at the vertices of the input mesh or at points in the interior of its faces.

\begin{table}[H]
\centering
\normalsize
\setlength{\tabcolsep}{6pt}
\caption{Architecture hyperparameters for the deformation model.}
\begin{tabular}{ll}
\toprule
\textbf{Component} & \textbf{Setting} \\\midrule
Prior and posterior encoder blocks & 4 each \\
Decoder blocks & 4 \\
Encoder and decoder widths & 1,024 and 512 \\
Latent tokens & 128 \\
Channels per token & 32 \\
Attention heads per transformer block & 16 \\
MLP expansion ratio & 4 \\
Local mesh attention heads & 4 \\
Key dimension per local head & 16 \\
Output dimension & 3 \\
\bottomrule
\end{tabular}
\end{table}

\subsection{Local Mesh Attention}
\label{apx:mesh}

Nearby points on different parts of a surface can move independently. We therefore define each query neighborhood by connectivity on the reference mesh $\mathcal M_0$. A point sampled on a face attends to its three vertices. A vertex attends to at most eight one-ring neighbors, selected by shortest incident edge length. We reconcile duplicate vertices along paired seams only when constructing adjacency and retain the original faces for decoding. An isolated vertex attends to itself and receives no update.

Between the third and fourth decoder blocks, four attention heads aggregate feature differences over this neighborhood. The final block and output layer map the updated feature to a 3D displacement.

\paragraph{Attention weights.} For head $a$, let $\mathbf q_i^a,\mathbf k_j^a\in\mathbb R^{16}$ be projections of the layer-normalized features and $\mathbf r_{ij}=\mathbf x_{0,j}-\mathbf x_{0,i}$. A two-layer network $\psi$ predicts one geometric bias per head. We normalize over valid neighbors $j\in\mathcal N(i)$.
\begin{equation}\label{eq:attention-weight}\adjustbox{max width=\linewidth}{$\displaystyle 
 w_{ij}^a=\operatorname{softmax}_{j\in\mathcal N(i)}
 \left[\frac{(\mathbf q_i^a)^\top(\mathbf k_j^a-\mathbf q_i^a)}4+
 \psi_a\big(10[\mathbf r_{ij},\|\mathbf r_{ij}\|]\big)\right].
$}\end{equation}
\paragraph{Gated residual.} Let $s_i^a=\sum_j w_{ij}^a\|\mathbf k_j^a-\mathbf q_i^a\|^2/16$. The gate receives the four concatenated queries and the four values of $\log(1+s_i^a)$. Its final affine map is initialized to zero.
\begin{equation}\label{eq:gated-update}
\begin{gathered} \mathbf g_i=\tanh G([\mathbf q_i,\log(1+\mathbf s_i)]),\\
 \mathbf h'_i=\mathbf h_i+\tfrac14\sum_{a=1}^4 g_i^a\sum_{j\in\mathcal N(i)}
 w_{ij}^a(\mathbf h_j-\mathbf h_i).\end{gathered}
\end{equation}
Each head weights differences of the original 512-channel features. At initialization the update is exactly zero.

\subsection{Learning the Prior Center}
\label{apx:train}
For an anchor deformation, we select up to two additional targets with the same rest vertices and face indices. We sample the reference surface once and reuse the face indices and barycentric coordinates for the targets in the group $\mathcal S$. Thus the encoders receive exactly the same reference points across deformations.

Let $u_j$ denote the posterior mean for target $j$ and let $\operatorname{sg}$ denote the identity in the forward pass with zero derivative in the backward pass. We supervise the prior center using
\begin{equation}\label{eq:prior-center}\adjustbox{max width=\linewidth}{$\displaystyle 
 \mathcal L_{\rm ctr}=\frac{1}{128\cdot32}
 \left\|m(X_0)-\operatorname{sg}\left(\frac{1}{|\mathcal S|}\sum_{j\in\mathcal S}u_j\right)\right\|_F^2 .
$}\end{equation}
We also stop the gradient at the input of the prior tower where it reads the shared point embedding. The center loss updates only the parameters specific to the prior. We draw the reconstruction code from the anchor posterior and train the posterior and decoder with its displacement error. The KL coefficient is zero in these runs.

\subsection{Surface and Edge Supervision}
The base model reconstructs the points used for encoding. During mesh fine-tuning, we sample the decoder queries $\mathcal Q$ separately from the encoder inputs. Each sampled edge contributes its two endpoints to $\mathcal Q$ and their pair to $\mathcal P$.
\begin{equation}\label{eq:surface-error}
\begin{gathered} \mathbf e_i=\widehat{\Delta\mathbf x}_i-\Delta\mathbf x_i,\\
 \mathcal L_{\rm disp}=\frac{\sum_{i\in\mathcal Q}\|\mathbf e_i\|^2}{3|\mathcal Q|},\\
 \mathcal L_{\rm edge}=\frac{\sum_{(i,j)\in\mathcal P}\|\mathbf e_i-\mathbf e_j\|^2}{3|\mathcal P|}.\end{gathered}
\end{equation}
The edge term measures the error in the change of an edge vector. A common translation of its endpoints cancels from this term. The displacement term still measures that translation.

\subsection{Optimization}\label{apx:optim}

\paragraph{Data scaling.} We train a separate model on each dataset using a cosine learning rate schedule with warm restarts. We clip gradients separately for the prior and the remaining parameters.
\begin{equation}\label{eq:scaling-loss}
 \mathcal L_{\rm base}=\mathcal L_{\rm disp}+10^{-3}\mathcal L_{\rm ctr}.
\end{equation}
\begin{table}[H]
\centering
\normalsize
\setlength{\tabcolsep}{6pt}
\caption{Optimization hyperparameters for the base model.}
\begin{tabular}{ll}
\toprule
\textbf{Component} & \textbf{Setting} \\\midrule
Optimizer& AdamW\\
Initial learning rate& $8\times10^{-5}$\\
Minimum learning rate& $8\times10^{-7}$\\
Restart period& 100,000 updates\\
Weight decay& $8\times10^{-6}$\\
Gradient clipping& 95th percentile, cap 1\\
Batch size& 24\\
Precision& BF16 mixed precision\\
\bottomrule
\end{tabular}
\end{table}
\paragraph{Mesh fine-tuning.} We add local mesh attention to the base decoder trained on all 5,881 trajectories and fine-tune the entire network with
\begin{equation}\label{eq:mesh-loss}
 \mathcal L_{\rm mesh}=\mathcal L_{\rm disp}+\mathcal L_{\rm edge}+10^{-3}\mathcal L_{\rm ctr}.
\end{equation}
\begin{table}[H]
\centering
\normalsize
\setlength{\tabcolsep}{6pt}
\caption{Surface sampling for training the deformation model.}
\begin{tabular}{lll}
\toprule
\textbf{Component} & \textbf{Base} & \textbf{Mesh} \\\midrule
Encoder samples& 512 & 512\\
Decoder queries& 512 shared & 192 separate\\
Edge endpoints& --- & $2\times32$\\
Random vertices& --- & 64\\
Area samples& 512 shared & 64 separate\\
\bottomrule
\end{tabular}
\end{table}
We fine-tune the network with a batch size of 24.

\section{Demonstration-Conditioned Dynamics}
\label{apx:dynapp}
\label{app:dynamics}

\subsection{Representing the Applied Load}
The load encoder observes the boundary conditions but has no access to the material parameters of the object. At each point, its 16 inputs comprise the local position, residual acceleration, signed boundary distance, boundary normal, relative boundary velocity, friction, restitution and a boundary indicator. We measure length in units of $\ell$ and time in seconds.

The indicator selects one of two multilayer perceptrons that share 128 attention queries and an output projection. With a prescribed boundary, we standardize all inputs. Otherwise, we standardize all but the residual acceleration, preserving its direction and mapping its magnitude $r$ to $0.25\,\operatorname{asinh}(r/0.25)$. When available, we separately project the logarithms of boundary softness, stiffness and damping.

\subsection{Spatial and Temporal Features}
At slot $j$ we concatenate the load token with the scaled state, velocity and reference tokens, in that order. We project these 128 channels and add embeddings of slot identity, log scale and rigid motion. Spatial attention lets loads applied to one part of the object influence features elsewhere. The two temporal operations use these features differently. The demonstration encoder pools over slots at each frame. The query model retains the slots and applies the same temporal predictor to each of their histories.

\begin{table}[H]
\centering
\normalsize
\setlength{\tabcolsep}{6pt}
\caption{Architecture hyperparameters for the dynamics model.}
\begin{tabular}{ll}
\toprule
\textbf{Component} & \textbf{Setting} \\\midrule
Spatial Transformer& 1 layer, 4 heads, width 128\\
Demonstration encoder& 2-layer GRU, 128-D context\\
Query predictor& 2-layer causal Transformer\\
Output per slot& 32 acceleration channels\\
Dynamics parameters& 972,192\\
\bottomrule
\end{tabular}
\end{table}
For observed frames we set $\dot Z_t=(Z_t-Z_{t-1})/(\tau_t-\tau_{t-1})$ for $t>0$ and initialize the first velocity to zero. We use a common rest code for the entire sequence.

We fix the mesh decoder and encoders of the deformation model in Tab.~\ref{tab:token-reconstruction} and train the dynamics model using AdamW with a batch size of 128 and an initial learning rate for this stage of $2\times10^{-5}$. For 80\% of the training examples, we predict the 31 frames of a query conditioned on a separate demonstration. For the remaining examples, we use the first 16 frames of a sequence to predict the subsequent 16 frames.

We balance the six query interactions and pair opposite shear directions with the same demonstration. With probability 0.2, we mask angular velocity and angular acceleration in both the demonstration and the query.

In Eq.~(\ref{eq:dynamics-loss}), we set $\lambda_z=0.01$ and $\lambda_v=0.001$. In each frame, we triple the weight of the position error for points whose ground-truth displacement is in the top quartile and exceeds 0.005 in normalized coordinates.

We subtract the decoder output at the reference code so that the predicted displacement vanishes in the reference configuration.

\subsection{Training and Inference}\label{apx:algo}

For each training pair, we align both trajectories to a common reference mesh and express the encoded displacements relative to $Z_{\mathrm{ref}}$. We infer a single context $c$ from the demonstrated motion and the loads computed from the observations and controls. Starting from the initial query state, we apply Eq.~(\ref{eq:integration}) recursively, predicting the token acceleration at each step from $c$ and the query history. During training, we evaluate the query loads using the recorded rigid motion. We backpropagate the loss in Eq.~(\ref{eq:dynamics-loss}) through the frozen decoder to train the load encoder, demonstration encoder and query predictor. At inference, the rigid pose evolves with the deformation while $c$ remains fixed. We compute the inertia from the decoded shape and evaluate the loads using the current surface, its estimated velocity and the prescribed controls. The rigid solver recomputes contact at each substep. The updated pose and the shape decoded from $\widehat Z_{t+1}$ determine the surface for the next interval.

\section{Dataset Construction}
\label{apx:data}
\label{app:benchmark}

\subsection{Reference and Target Pairs}
For representation learning, we pair a rest mesh with each available non-reference frame of a trajectory. We sample a triangle on the rest surface in proportion to its area and transfer the barycentric coordinates of the sample to the corresponding target triangle. This construction preserves point correspondence as the triangle changes shape.

\subsection{Training Sets}
We construct five training sets from MPM, PartNet-Mobility and PokeFlex. The PokeFlex component is fixed at 47 trajectories from 18 geometries, contributing 7,277 target frames to each set. We vary the number of MPM and PartNet-Mobility trajectories.

\begin{table}[H]
\centering
\small
\setlength{\tabcolsep}{6pt}
\caption{Composition of the training sets for deformation reconstruction.}
\begin{tabular}{rrrrrr}
\toprule
\textbf{Trajectories} & \textbf{MPM} & \textbf{PartNet-Mobility} & \textbf{PokeFlex} & \textbf{Geometries} & \textbf{Frames} \\
\midrule
100 & 37 & 16 & 47 & 44 & 8,920\\
400 & 243 & 110 & 47 & 194 & 18,220\\
800 & 517 & 236 & 47 & 394 & 30,620\\
2,400 & 1,697 & 656 & 47 & 1,194 & 132,186\\
5,881 & 4,035 & 1,799 & 47 & 4,002 & 463,756\\
\bottomrule
\end{tabular}
\end{table}

\subsection{Representation Validation}
We use a common validation set of 292 MPM and 200 PartNet-Mobility trajectories. Its 424 geometries are disjoint from the five training sets. We evaluate 36,886 non-reference frames with deterministic sampling and no augmentation. We use this split for model selection.

\subsection{Constructing Interaction Pairs}\label{apx:pairs}

We group MPM trajectories by geometry and material parameters. We are expanding the training set toward a target of approximately 7,864 trajectories across four material families (elastic, plastic, sand and snow) and six interactions (drop, press, paired jets, shear, uniform gust and poke). An unseen geometry is absent from both the representation and dynamics training sets.

For cross-interaction prediction, we pair different interactions from the same group. The demonstration and query need no temporal alignment and may differ in duration. For motion continuation, the demonstration is a prefix of the query trajectory. Prediction starts at the last observed frame under the remaining controls.

We evaluate demonstration loads on the observed surface. When predicting both shape and pose, we compute query loads from the prescribed controls, predicted surface positions and velocities, and current time.

\section{Experimental Settings}
\label{apx:eval}
\label{app:settings}

\subsection{Posterior Reconstruction}
For each validation frame, we encode the displacements of 512 surface samples. We use the posterior mean as the deformation code and decode displacements at 192 independently sampled surface points, including both endpoints of 32 mesh edges. We report $\mathcal L_{\rm disp}+\mathcal L_{\rm edge}$ as defined in Appendix C.5 for both decoders (Tab.~\ref{tab:token-reconstruction}).

For the reconstruction in Fig.~3, we optimize the 128 tokens for 800 Adam steps per frame.

\subsection{Trajectory Error}
Let $\Omega_t$ contain the corresponding points scored at time $t$. For world positions in meters, we compute the following error in millimeters over the scored frames $\mathcal T$. Using only the final frame gives the final-frame RMSE.
\begin{equation}\label{eq:world-rmse}\adjustbox{max width=\linewidth}{$\displaystyle 
 E_{\rm world}=10^3\sqrt{\frac{\sum_{t\in\mathcal T}\sum_{i\in\Omega_t}
 \|\widehat{\mathbf x}^{\rm world}_{t,i}-\mathbf x^{\rm world}_{t,i}\|_2^2}
 {\sum_{t\in\mathcal T}|\Omega_t|}} .
$}\end{equation}
\subsection{Inputs and Comparisons}

\paragraph{Validation.} We use 244 pairs of interactions from 221 geometries for validation. For each pair, we predict the motion under each interaction given the other as the demonstration. We select the dynamics model using the mean normalized surface RMSE over the resulting 488 predictions.

\paragraph{Test set.} We evaluate one query for each of 80 seen and 80 unseen geometries. We select distinct interactions for the demonstration and the query from five types of motion, namely drops, presses, paired jets, shear and uniform gusts. Each of the 20 ordered combinations occurs four times in each split, with matching material parameters across the two splits.

\paragraph{External forces.} At the beginning of each of the 31 simulation intervals, we recompute the external accelerations from the prescribed controls and the ground-truth positions and velocities of 512 surface points. We transform the accelerations to the recorded body frame and remove the translational and angular acceleration components. All methods use the same residual accelerations (Tab.~\ref{tab:baseline-access}). These inputs approximate the external forcing and do not recover individual MPM substep impulses.

\begin{table}[H]
\centering
\normalsize
\setlength{\tabcolsep}{11pt}
\caption{Inputs and representations for the comparison in Tab.~\ref{tab:dynamics-baselines}. All methods use the same initial state, recorded poses and reconstructed accelerations.}
\label{tab:baseline-access}
\begin{tabular}{lll}
\toprule
Method & Demonstration & Prediction space \\
\midrule
Surface-GNS & Motion and forces & Surface points \\
NeuROK & None & Reduced coordinates \\
\model{} & Motion and forces & Deformation tokens \\
\bottomrule
\end{tabular}
\end{table}

\paragraph{Deformation metrics.} We align the corresponding points at each frame by fitting a rotation and a translation without scaling. In the ground-truth body frame, we compute CD as the average of the two directed mean Euclidean distances to the nearest neighbors. Corr.\ measures the mean Euclidean distance between corresponding points. For EPE, we compute the Euclidean norm of the difference between the predicted and ground-truth displacement vectors and average over all points and the 30 intervals between predicted frames. We average each metric over queries with equal weight.

\subsection{Baseline Models}
\label{app:baseline-details}
Surface-GNS adapts GNS~\citep{pmlr-v119-sanchez-gonzalez20a} to surface points. Its training set shares 44 geometries with the test set but no trajectories. The seen and unseen splits refer to the training set of \model{}.

We use the released NeuROK~\citep{geng2026neurok} weights with an implicit Euler solver and constrain each reduced coordinate to $[-7.5,7.5]$. We use this adaptation for diagnostic purposes and include all trajectories that reach the bounds.

\section{Additional Analyses}
\label{apx:tests}
\label{app:analyses}

\subsection{Analysis of the Deformation Code}
For two observations of the same rest mesh, the decoder receives the same reference points. The posterior code can vary with the observation, while the prior center $m(X_0)$ depends only on the reference mesh.

For a group of targets $\{X_j\}$ at corresponding points, let $\bar X$ be their mean. Any single reconstruction $Y$ shared across the group satisfies
\begin{equation}\label{eq:code-variation}
\begin{gathered} \frac1{|\mathcal S|}\sum_{j\in\mathcal S}\|X_j-Y\|_F^2
 =\frac1{|\mathcal S|}\sum_{j\in\mathcal S}\|X_j-\bar X\|_F^2+\|\bar X-Y\|_F^2 .\end{gathered}
\end{equation}
The first term measures the variation among the target shapes and is independent of $Y$. A shared reconstruction attains its minimum error at $Y=\bar X$. A separate posterior code for each observation allows the decoder to represent this variation. Since the decoder is nonlinear, decoding the mean code need not yield the mean shape.

\subsection{Tracking Material Points}
Framewise CD allows a point to change its nearest neighbor at every frame. Trajectory Chamfer instead matches each track to the track with the smallest time-averaged squared distance. We average these minima over tracks in both directions and take the square root for each query.

For known correspondences, we compute point RMSE over all points and frames. For velocity RMSE, we divide successive displacement vectors by the elapsed time before comparing them. Tab.~\ref{tab:sim-extra} averages the per-query errors.

\begin{table}[H]
\centering
\small
\setlength{\tabcolsep}{5pt}
\caption{\textbf{Trajectory errors on simulated deformations.} We measure trajectory Chamfer distance and point RMSE in mm and velocity RMSE in mm/s. We include the 43 queries on which the implicit solver reaches its bound.}
\label{tab:sim-extra}
\begin{tabular}{lccc}
\toprule
Method & Trajectory CD $\downarrow$ & Velocity RMSE $\downarrow$ & Point RMSE $\downarrow$ \\
\midrule
Surface-GNS & 32.99 & 206.61 & 46.21 \\
NeuROK & 11.91 & 105.53 & 17.68 \\
\model{} (ours) & \textbf{9.41} & \textbf{63.98} & \textbf{12.68} \\
\bottomrule
\end{tabular}
\end{table}
\subsection{Token Representation Reconstruction}
\begin{table}[H]
\centering
\small
\caption{\textbf{Effect of training set size on deformation reconstruction.} We sum the mean squared errors in displacement and relative displacement along edges on 36,886 held-out frames. We sample decoder queries independently and report losses in units of $10^{-6}$.}
\label{tab:token-reconstruction}
\adjustbox{max width=\linewidth}{%
\begin{tabular}{@{}rrrr@{}}
\toprule
Trajectories & Geometries & Training frames & Val loss $\downarrow$ \\
\midrule
100 & 44 & 8,920 & 1926.75 \\
400 & 194 & 18,220 & 384.33 \\
800 & 394 & 30,620 & 321.79 \\
2,400 & 1,194 & 132,186 & 192.87 \\
5,881 & 4,002 & 463,756 & \textbf{101.68} \\
\bottomrule
\end{tabular}}
\end{table}

\subsection{Real-World Motion}
\label{app:real}
Deform360 tests transfer across recordings of the same object. We predict 23 frames from the initial query state for 70 pairs drawn from 42 demonstrations of 28 objects. For motion continuation on PhysTwin, we observe 24 frames and predict the next 24 in 21 sequences (Tab.~\ref{tab:external-endpoints}). We report the shorter sequence with 15 target frames separately (Tab.~\ref{tab:real-shape}).

We fit only the global parameters of PhysTwin to the demonstration with 20 CMA-ES iterations. For AdaptiGraph~\citep{zhang2024adaptigraph}, we choose among the released rope, cloth and granular models and 29 settings per model by minimizing Chamfer distance on the demonstration. We retain all four Deform360 queries where the implicit NeuROK solver reaches its bound (Appendix~\ref{app:baseline-details}).

We measure errors in world coordinates. CD, Corr.\ and point RMSE use points visible in each frame, EPE and velocity RMSE use points visible in both adjacent predicted frames, and trajectory CD uses complete tracks. We weight eligible points or pairs equally within each query. Across queries, we take the arithmetic mean for each distance and the quadratic mean for each RMSE.

\begin{table}[H]
\centering
\small
\setlength{\tabcolsep}{4pt}
\caption{\textbf{Motion prediction on real data.} We report errors over the full prediction in mm, except for velocity RMSE (mm/s). Bold indicates the lowest error among the methods shown. On the 21 full-length sequences, PhysTwin (omitted) achieves lower CD, Corr., trajectory CD and point RMSE than G-Inverse.}
\label{tab:real-shape}
\begin{tabular*}{\linewidth}{@{\extracolsep{\fill}}llrrrrrr@{}}
\toprule
Dataset & Method & CD $\downarrow$ & Corr. $\downarrow$ & EPE $\downarrow$ & Traj. CD $\downarrow$ & Vel. RMSE $\downarrow$ & RMSE $\downarrow$ \\
\midrule
Deform360 & PhysTwin (CMA) & 11.44 & 23.21 & 2.78 & 20.30 & 186.32 & 41.31 \\
 & AdaptiGraph & 4.79 & 9.93 & 1.19 & 9.07 & 64.10 & 16.92 \\
 & Surface-GNS & 20.67 & 50.93 & 6.31 & 47.89 & 213.88 & 67.03 \\
 & NeuROK & 3.85 & 7.54 & 0.95 & 7.78 & 52.47 & 13.26 \\
 & \model{} (ours) & \textbf{3.09} & \textbf{6.46} & \textbf{0.83} & \textbf{6.16} & \textbf{45.74} & \textbf{10.24} \\
\midrule
PhysTwin & AdaptiGraph & 14.83 & 16.30 & 2.11 & 21.81 & 88.60 & 27.78 \\
 & Surface-GNS & 48.71 & 60.36 & 7.18 & 76.15 & 240.85 & 79.30 \\
 & NeuROK & 15.95 & 17.57 & 2.19 & 23.37 & 92.05 & 30.45 \\
 & \model{} (ours) & \textbf{12.29} & \textbf{13.50} & \textbf{1.89} & \textbf{16.92} & \textbf{77.17} & \textbf{21.45} \\
\midrule
Short sequence & AdaptiGraph & 13.74 & 13.74 & 2.30 & 17.57 & 89.69 & 17.19 \\
 & Surface-GNS & 27.32 & 27.34 & 5.19 & 35.90 & 166.18 & 34.53 \\
 & NeuROK & 12.32 & 12.32 & 2.28 & 16.21 & 88.27 & 16.00 \\
 & \model{} (ours) & \textbf{6.99} & \textbf{6.99} & \textbf{2.22} & \textbf{7.50} & \textbf{80.36} & \textbf{7.69} \\
\bottomrule
\end{tabular*}
\end{table}

\subsection{Impacts and Local Contact}
We compare two estimates of the velocity change along the impact direction on ten Contact-Force~\citep{velikova2026odeform} pairs. The shared estimate uses the first interval of the demonstration. The calibrated estimate is specific to each object.

To assess local deformation, we compare mean distances over the contact region and the entire surface for 18 PokeFlex~\citep{obrist2024pokeflex} queries using the recorded probe motion and force.

\begin{table}[H]
\centering
\small
\setlength{\tabcolsep}{6pt}
\caption{\textbf{Quantitative comparison on Contact-Force and PokeFlex.} We report RMSE for impacts and mean distances for PokeFlex in mm. We retain all 18 PokeFlex queries, on each of which the implicit solver reaches its bound.}
\label{tab:contact-tests}
\begin{tabular}{lcccccc}
\toprule
& \multicolumn{2}{c}{Shared impact} & \multicolumn{2}{c}{Calibrated impact} & \multicolumn{2}{c}{PokeFlex} \\
\cmidrule(lr){2-3}\cmidrule(lr){4-5}\cmidrule(lr){6-7}
 & Full $\downarrow$ & Final $\downarrow$ & Full $\downarrow$ & Final $\downarrow$ & Surface $\downarrow$ & Contact $\downarrow$ \\
\midrule
Surface-GNS & 35.50 & 58.80 & 35.50 & 58.79 & 179.50 & 87.37 \\
NeuROK & 11.49 & 17.13 & 11.55 & 17.19 & 9.14 & 12.21 \\
\model{} (ours) & \textbf{10.65} & \textbf{15.24} & \textbf{9.43} & \textbf{13.27} & \textbf{5.36} & \textbf{11.88} \\
\bottomrule
\end{tabular}
\end{table}
\subsection{Demonstration Processing and Prediction Time}
Demonstration time covers context encoding for \model{} and model and parameter selection for AdaptiGraph (Tab.~\ref{tab:real-speed}). NeuROK uses no demonstration, and its prediction time excludes basis construction.

We time each query once with GPU synchronization after one warm-up per group. We include prediction at the evaluation points and exclude loading, rendering and scoring.

\begin{table}[H]
\centering
\small
\setlength{\tabcolsep}{4pt}
\caption{\textbf{Computation time on real data.} We report median times in seconds. PhysTwin fitting times come from 42 demonstrations on an A100. We use an H200 for all other measurements and follow Tab.~\ref{tab:external-endpoints} for method selection.}
\label{tab:real-speed}
\adjustbox{max width=\linewidth}{%
\begin{tabular}{llrrrrr}
\toprule
\textbf{Dataset} & \textbf{Stage} & \textbf{PhysTwin (CMA)} & \textbf{AdaptiGraph} & \textbf{Surface-GNS} & \textbf{NeuROK} & \textbf{\model{}} \\
\midrule
Deform360 & Demonstration & 186.88 & 0.441 & \textbf{0.014} & --- & 0.100 \\
& Prediction & 1.155 & \textbf{0.148} & 0.448 & 9.060 & 2.409 \\
\midrule
PhysTwin & Demonstration & --- & 0.396 & \textbf{0.014} & --- & 0.098 \\
& Prediction & --- & \textbf{0.115} & 0.365 & 9.640 & 1.980 \\
\midrule
Short sequence & Demonstration & --- & 0.362 & \textbf{0.014} & --- & 0.099 \\
& Prediction & --- & \textbf{0.058} & 0.242 & 5.639 & 1.361 \\
\bottomrule
\end{tabular}}
\end{table}

\clearpage
\section{Qualitative Results}
\label{apx:discussion}
\label{app:results}
\label{app:qualitative}
The first twelve examples in Fig.~\ref{fig:dynamics1-textured} show earlier predictions. The last six are from the validation set. We report quantitative results from separate runs.\par\medskip

\newcommand{\novelpanel}[2]{%
  \begin{minipage}[t]{\dimexpr(\textwidth-\columnsep)/2\relax}
    \centering\footnotesize
    \setlength{\tabcolsep}{0pt}%
    \begin{tabular}{@{}p{0.20\linewidth}c@{}}
      & \makebox[0.79\linewidth]{\small\textbf{#2}} \\[1pt]
      & \makebox[0.79\linewidth]{%
        \makebox[0.263\linewidth]{Initial}%
        \makebox[0.263\linewidth]{Intermediate}%
        \makebox[0.263\linewidth]{Final}} \\[3pt]
      \multicolumn{2}{@{}c@{}}{\begingroup\setlength{\fboxsep}{0pt}%
        \colorbox[RGB]{244,249,253}{%
          \makebox[0.20\linewidth][l]{\hspace{3pt}\raisebox{-0.35\height}{Demo}}%
          \makebox[0.79\linewidth]{\novelstrip{#1}{demo}}}%
        \endgroup} \\[1pt]
      Novel GT & \novelstrip{#1}{gt} \\[1pt]
      \shortstack[l]{Novel\\prediction} & \novelstrip{#1}{prediction}
    \end{tabular}
  \end{minipage}%
}
\newcommand{\novelstrip}[2]{%
  \def\rowname{#2}\def\demorow{demo}%
  \ifx\rowname\demorow
    \panelonwhite{255 255 255 255 255 255}{0.79\linewidth}{novel/#1-#2}%
  \else
    \raisebox{-0.5\height}{\includegraphics[width=0.79\linewidth]{figures/qualitative/novel/#1-#2.png}}%
  \fi
}
\newcommand{\panelonwhite}[3]{%
  \begingroup
  \pdfximage attr {/Mask [#1]} {figures/qualitative/#3.png}%
  \raisebox{-0.5\height}{\resizebox{#2}{!}{\pdfrefximage\pdflastximage}}%
  \endgroup}
\begingroup
\begingroup
\newcommand{\figfourframe}[1]{\panelonwhite{192 255 192 255 192 255}{0.263\linewidth}{#1}}
\expandafter\def\csname figfour-strawberry-demo\endcsname{\figfourframe{crossload-strawberry-demo-t000}\figfourframe{crossload-strawberry-demo-t008}\figfourframe{crossload-strawberry-demo-t020}}
\expandafter\def\csname figfour-bread-demo\endcsname{\figfourframe{crossload-bread-demo-t000}\figfourframe{crossload-bread-demo-t012}\figfourframe{crossload-bread-demo-t024}}
\expandafter\def\csname figfour-strawberry-gt\endcsname{\figfourframe{strawberry-gt-t000}\figfourframe{strawberry-gt-t070}\figfourframe{strawberry-gt-t310}}
\expandafter\def\csname figfour-bread-gt\endcsname{\figfourframe{bread-gt-t000}\figfourframe{bread-gt-t144}\figfourframe{bread-gt-t310}}
\expandafter\def\csname figfour-strawberry-prediction\endcsname{\figfourframe{strawberry-ours-t000}\figfourframe{strawberry-ours-t070}\figfourframe{strawberry-ours-t310}}
\expandafter\def\csname figfour-bread-prediction\endcsname{\figfourframe{bread-ours-t000}\figfourframe{bread-ours-t144}\figfourframe{bread-ours-t310}}
\renewcommand{\novelstrip}[2]{\csname figfour-#1-#2\endcsname}
\noindent
\novelpanel{strawberry}{Strawberry}%
\hfill
\novelpanel{bread}{Bread}\par\vspace{14pt}
\endgroup
\noindent
\renewcommand{\novelstrip}[2]{\panelonwhite{192 255 192 255 192 255}{0.79\linewidth}{novel/#1-#2}}%
\novelpanel{apple}{Apple}%
\hfill
\renewcommand{\novelstrip}[2]{\panelonwhite{244 249 243 249 240 246}{0.79\linewidth}{novel/#1-#2}}%
\novelpanel{case-01}{Jar}\par\vspace{14pt}
\noindent
\novelpanel{case-02}{Figurine}%
\hfill
\novelpanel{case-03}{Blue figurine}\par\vspace{14pt}
\noindent
\novelpanel{case-04}{Cake}%
\hfill
\novelpanel{case-05}{Pot}\par
\endgroup
\clearpage
\noindent
\begingroup
\renewcommand{\novelstrip}[2]{\panelonwhite{201 205 213 217 226 230}{0.79\linewidth}{novel/#1-#2}}%
\novelpanel{validation-cake}{Cake}%
\hfill
\novelpanel{training-vase}{Vase}\par\vspace{14pt}
\noindent
\novelpanel{training-toy-rabbit}{Toy rabbit}%
\hfill
\novelpanel{training-patterned-bowl}{Patterned bowl}\par
\endgroup
\par\vspace{14pt}

\noindent
\novelpanel{v0491}{Can}%
\hfill
\novelpanel{v2241}{Penguin}\par\vspace{14pt}
\noindent
\novelpanel{v0761}{Moka pot}%
\hfill
\novelpanel{v0550}{Plush toy}\par
\clearpage
\noindent
\novelpanel{v0091}{Mug}%
\hfill
\novelpanel{v1490}{Robot}\par\medskip
\noindent\begin{minipage}{\linewidth}\captionsetup{hypcap=false}

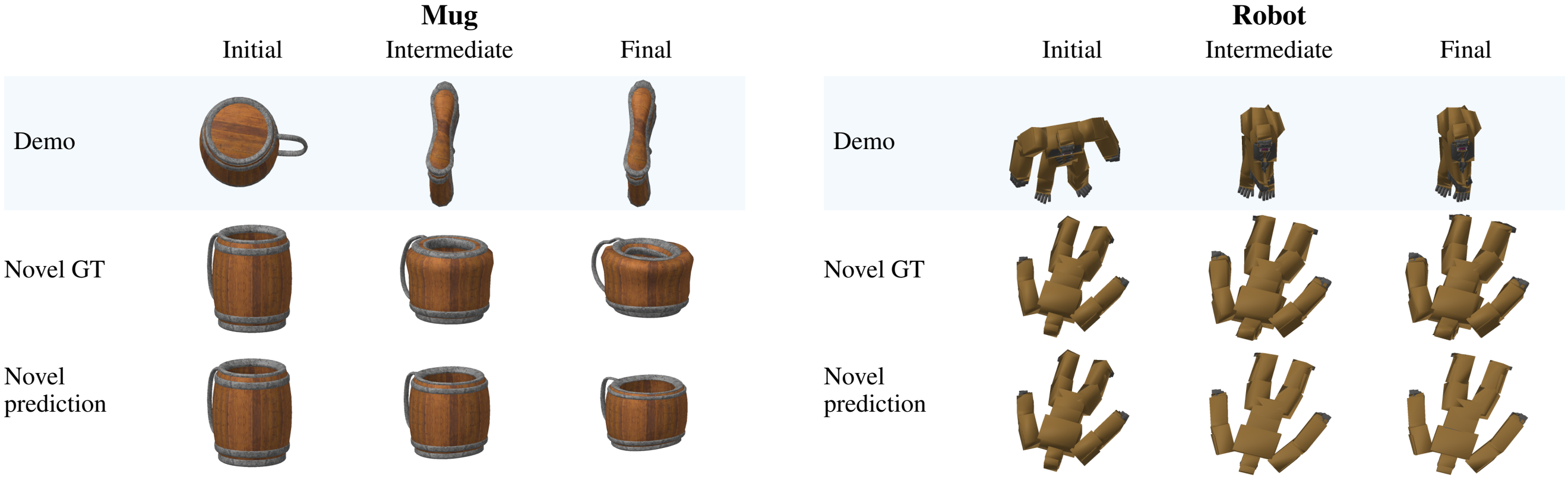
\captionof{figure}{\textbf{Prediction under novel interactions.} The top row shows the demonstration. The next two rows compare the simulated and predicted responses to a new interaction at matching times.}
\label{fig:dynamics1-textured}\end{minipage}\par\medskip

\section{Discussion}
\label{apx:limits}
\label{app:limitations}
\subsection{Kinematics and Dynamics}
NeuROK~\citep{geng2026neurok} learns a space of object configurations and simulates motion in the learned coordinates. Objects with the same configuration space can exhibit different dynamics under the same force. We condition the evolution of the deformation coordinates on the observed motion of the object and the forces that produced it.

\subsection{Identifiability and Limitations}
A demonstration constrains the response along the motion it excites. For example, two objects may compress by similar amounts during a press but differ substantially in their resistance to shear. If their observed histories coincide, a deterministic encoder will assign them the same context. A prediction for shear must then rely on the relation between compression and shear seen in the training data.

Our formulation also assumes point correspondence and access to the loading or a suitable control signal. Future work could explore how to choose an interaction that reveals properties left uncertain by the demonstration. For example, after observing an object under compression, we could apply a tangential force to probe its resistance to shear.

\end{document}